\documentclass[11pt]{article}

\usepackage[preprint]{acl}

\usepackage{amsmath,amsfonts,bm}

\def\secref#1{section~\ref{#1}}

\def\eqref#1{equation~\ref{#1}}

\def\Algref#1{Algorithm~\ref{#1}}

\def\1{\bm{1}}

\DeclareMathAlphabet{\mathsfit}{\encodingdefault}{\sfdefault}{m}{sl}
\SetMathAlphabet{\mathsfit}{bold}{\encodingdefault}{\sfdefault}{bx}{n}

\usepackage{times}
\usepackage{latexsym}
\usepackage[T1]{fontenc}
\usepackage[utf8]{inputenc}
\usepackage{microtype}
\usepackage{inconsolata}

\usepackage{graphicx}
\usepackage{booktabs}
\usepackage{enumitem}
\usepackage{colortbl}
\usepackage{bbm}
\usepackage{algorithm}
\usepackage{algpseudocode}
\usepackage[most]{tcolorbox}

\definecolor{promptbg}{RGB}{245, 245, 250}
\definecolor{promptborder}{RGB}{100, 100, 180}
\newtcolorbox{promptbox}[1][]{%
    enhanced,
    colback=promptbg,
    colframe=promptborder,
    fonttitle=\bfseries,
    title=#1,
    left=5pt,
    right=5pt,
    top=5pt,
    bottom=5pt,
}

\graphicspath{{figures/}}

\newcommand{\method}{\textsc{Ace}}

\title{Beyond Consensus: Anchoring Self-Evolving Reasoning in Code Execution}

\author{Qiyuan Chen\textsuperscript{1,2},
  Yuze Zhao\textsuperscript{2},
  Jiahe Chen\textsuperscript{1},
  Yingda Chen\textsuperscript{2}\thanks{Corresponding author.},
  Jian Wu\textsuperscript{1}\textsuperscript{$\ast$} \\
  \textsuperscript{1}Zhejiang University, \textsuperscript{2}Alibaba Group\\
  \texttt{chenqiyuan1012@gmail.com}}

\begin{document}
\maketitle

\begin{abstract}
Reinforcement learning with verifiable rewards has driven strong progress in mathematical reasoning, but self-evolving methods that generate their own problems lack reference answers. Existing frameworks rely on the Solver's majority vote for pseudo-labels; this signal often fails on hard boundary problems and trains the model on shared errors. To address this challenge, we propose Anchored Co-Evolution (\method{}), a framework that grounds self-evolution in deterministic code execution rather than model consensus. In \method{}, a frozen Coder writes a program for each generated question, and the framework uses this single artifact in three practical ways at no extra query cost: (1) establishing verified ground-truth labels through execution consensus, (2) guiding intermediate reasoning steps via privileged step reweighting, and (3) promoting curriculum diversity using code embeddings. Across four backbones, \method{} achieves the highest average accuracy on seven math benchmarks, while the learned reasoning gains transfer effectively to non-mathematical domains, with steady multi-round improvements and no training collapse.
\end{abstract}

\section{Introduction}
\label{sec:introduction}


Reinforcement learning with verifiable rewards (RLVR) has become a central driver of recent progress in mathematical reasoning \citep{shao2024deepseekmath,lambert2024tulu,guo2025deepseek,yu2026dapo}. The setup is simple: given a problem whose answer is known in advance, the model is rewarded only when its final answer matches the reference answer. The effectiveness of this approach rests on verification: because checking against an existing answer requires no subjective judgment, the reward is both trustworthy and cheap to compute, allowing RLVR to scale to large problem volumes without human intervention \citep{lambert2024tulu,guo2025deepseek,yu2026dapo}.


Recent self-evolving frameworks remove the dependence on human-provided problems by co-training a Challenger that proposes tasks and a Solver that learns to solve them \citep{zhao2026absolute,huang2025r}. Because self-generated problems lack reference answers, however, existing methods reconstruct pseudo-labels by taking the Solver's own majority vote across sampled rollouts \citep{huang2025r,wang2022self,zuo2026ttrl}. This reintroduces a training signal, but it is no longer verifiable in the original sense. The label is only as reliable as the Solver itself, and it degrades most severely on the very boundary problems these frameworks target \citep{huang2025r,liao2026tool}. When the Challenger is rewarded for problems the Solver solves only about half the time, majority voting on this frontier becomes unstable: a shared misconception can make the vote confidently wrong, and the loop risks training on its own errors as if they were correct \citep{huang2025r,liao2026tool}.


The difficulty here lies not with voting itself, but with its source: a pseudo-label drawn from the learner cannot provide independent evidence of correctness. What, then, could a self-evolving loop use as an external reference when no human answer key exists? Our answer is to obtain the label from computation rather than consensus. A math problem of this kind can be formalized as a short piece of executable code \citep{gao2023pal,chen2022program,zhou2024solving}. Unlike stochastic text rollouts, code execution is deterministic: it returns the same result every time, regardless of which Solver is being trained or how that Solver answers. The label is therefore settled before the Solver responds and does not shift as the policy evolves. In this view, the natural object to attach to each generated problem is not a vote over sampled answers, but the code that formalizes it \citep{gao2023pal,chen2022program,zhou2024solving}.


Building on this observation, we introduce a frozen \emph{Coder} that writes a short Python program for each generated problem and executes it in a sandbox to produce the label. Crucially, a program offers more than a terminal answer. Because it can be read, it exposes how the problem is meant to be solved; we provide it to the Solver as privileged information during training (withheld at inference) to guide intermediate reasoning steps without overriding the verified terminal reward \citep{lightman2024let,wang2024math,cui2025process}. Because programs can be compared, structurally similar solutions map to similar code even when the phrasing differs; we use distances in code-embedding space to reward the Challenger for producing genuinely new skills rather than reworded variants \citep{guo2020graphcodebert,guo2022unixcoder}. We combine these components in \textbf{\method{} (Anchored Co-Evolution)}, turning a single synthesized program into an anchor for verified labels, privileged step reweighting, and curriculum diversity.


We evaluate \method{} across diverse model architectures and scales on seven mathematical benchmarks as well as multi-disciplinary reasoning suites. \method{} achieves the highest average accuracy across all four backbones, with steady multi-round improvements and no optimization collapse. Systematic ablations further confirm that all three uses of the anchor program contribute distinct, complementary gains, and that privileged step reweighting remains resilient to variations in Coder capacity.

Our contributions are summarized as follows:
(1)~\textbf{A verifiable formulation for self-evolution.} We reveal why majority-vote pseudo-labels degrade on boundary problems and show that deterministic code execution provides a reliable external reference for autonomous reasoning.
(2)~\textbf{The \method{} framework.} We ground self-evolution in a single synthesized program, utilizing it at no extra query cost for verified terminal rewards, privileged step-level guidance, and structural curriculum diversity.
(3)~\textbf{Comprehensive evaluation.} Across four backbones, \method{} achieves superior performance on seven mathematical benchmarks, transfers effectively to general reasoning tasks, and maintains stable co-evolution without training collapse.
\section{Background and Motivation}
\label{sec:background}

We first describe the label-free self-play framework behind \method{}, using R-Zero~\citep{huang2025r} as a representative baseline, and then empirically test its core assumption.

\subsection{Preliminaries: Self-Evolving Reasoning via Self-Play}
\label{sec:prelim}

Label-free reasoning co-evolution sets up two complementary roles from the same base model: a \textbf{Challenger} $Q_\theta$ that generates synthetic questions $q$, and a \textbf{Solver} $S_\phi$ that attempts to answer them. The two policies are trained alternately using Group Relative Policy Optimization (GRPO)~\citep{shao2024deepseekmath}.

During the \emph{Challenger phase}, the Solver is frozen and used to measure question difficulty. For each generated question $q$, the Solver is sampled $N$ times to produce candidate answers $\{y_1, \dots, y_N\}$. The agreement among these answers is measured by the consensus rate:
\begin{equation}
s(q) = \frac{1}{N} \max_{a} \bigl| \{ k : y_k \equiv a \} \bigr|.
\label{eq:selfconsistency}
\end{equation}
Questions with $s(q) = 1.0$ are already mastered and offer little learning signal, while those with $s(q) = 0$ are too difficult. To focus on the Solver's learning frontier, the Challenger is rewarded for generating questions with maximum uncertainty, $R_{\mathrm{unc}}(q) = \min(s(q),\, 1 - s(q))$, which peaks at $s(q) = 0.5$. A lexical diversity penalty is subtracted to discourage repetitive question patterns.

During the \emph{Solver phase}, the frozen Challenger supplies boundary problems where the Solver is uncertain ($s(q) \approx 0.5$). Because synthetic problems lack reference answers, the framework uses the Solver's own majority vote across the $N$ sampled rollouts as the pseudo-label:
\begin{equation}
\hat{y}(q) = \arg\max_{a} \bigl| \{ k : y_k \equiv a \} \bigr|.
\label{eq:pseudolabel}
\end{equation}
The Solver is then trained via reinforcement learning using the binary outcome reward $\mathbbm{1}[\, y \equiv \hat{y}(q) \,]$.

Under this formulation, all supervision comes directly from the Solver itself: $s(q)$ filters the curriculum, while $\hat{y}(q)$ determines correctness. The self-evolution loop therefore relies on a critical assumption: that majority consensus remains reliable on boundary problems chosen specifically for high uncertainty.

\subsection{Pilot Study: Consensus Is Not Verification}
\label{sec:pilot}

To test whether unverified consensus can reliably sustain self-play, we evaluate label accuracy on boundary problems ($s(q) \approx 0.5$). Using Qwen3-4B-Base as both Solver and Coder, we benchmark pseudo-labels against ground truth across GSM8K, MATH-500, and AMC.

\begin{figure}[t]
\centering
\includegraphics[width=\linewidth]{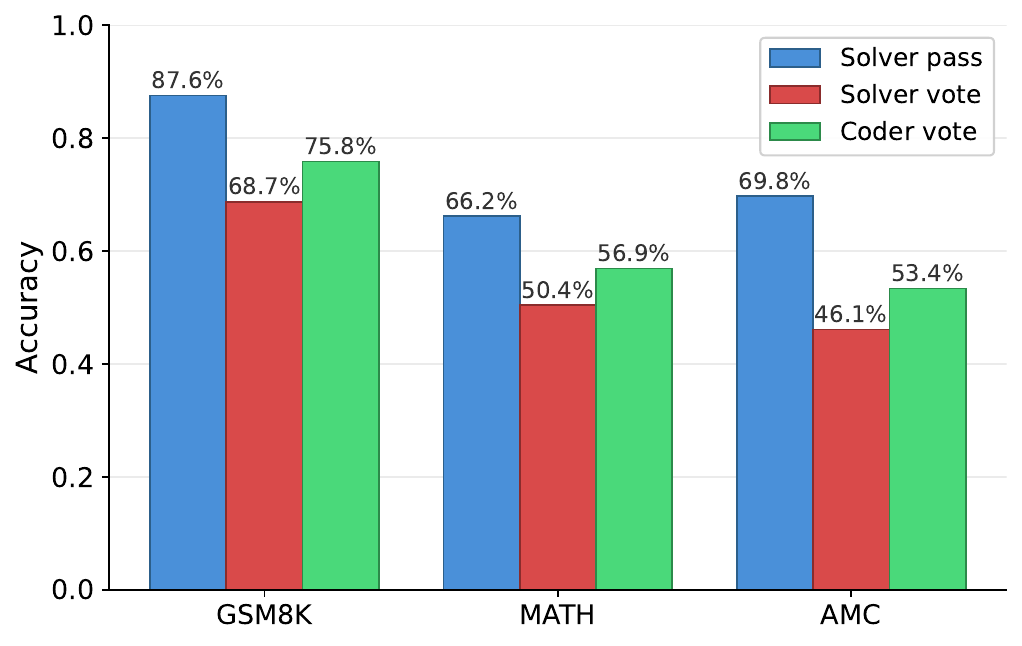}
\caption{Label accuracy on boundary problems ($s(q) \approx 0.5$). \textbf{Solver pass}: whether the ground-truth answer appears at least once among $N$ samples; \textbf{Solver vote}: accuracy of the ungrounded majority pseudo-label; \textbf{Coder vote}: accuracy of execution consensus across independently generated programs.}
\label{fig:pilot}
\vspace{-6mm}
\end{figure}

The empirical findings reveal a severe flaw in ungrounded self-play (Figure~\ref{fig:pilot}). On boundary problems, majority-vote accuracy drops substantially—reaching only 50.4\% on MATH and 46.1\% on AMC, meaning roughly half of the pseudo-labels are outright incorrect. Crucially, this accuracy falls well below the Solver's own pass rate (>66\% across all three benchmarks). This wide gap shows that while the model often generates the correct reasoning trajectory in some rollouts, that valid solution is easily outvoted by common errors.

Outvoting correct rollouts causes more than random label noise: it leads to \emph{gradient inversion}. When majority voting selects a common error as the pseudo-label $\hat{y}(q)$, optimization rewards flawed rollouts and actively penalizes correct ones. As a result, the model is trained to unlearn valid reasoning and reinforce its own mistakes. This issue compounds across rounds, as inverted gradients pull subsequent checkpoints deeper into shared failure modes, further degrading future consensus.

In contrast, execution-grounded labels produced by a frozen Coder maintain high accuracy across all benchmarks (Figure~\ref{fig:pilot}). This advantage does not stem from a stronger model, as both roles share the same base weights, but from code execution. Independently generated programs rarely share identical implementation bugs; when candidate scripts execute in a sandbox and reach the same answer, they provide reliable external verification. Grounding self-play in deterministic execution breaks this error cycle, offering a stable anchor for continuous self-evolution.

\section{Method}
\label{sec:method}

\subsection{Overview}
\label{sec:overview}

\begin{figure*}[t]
\centering
\includegraphics[width=\textwidth]{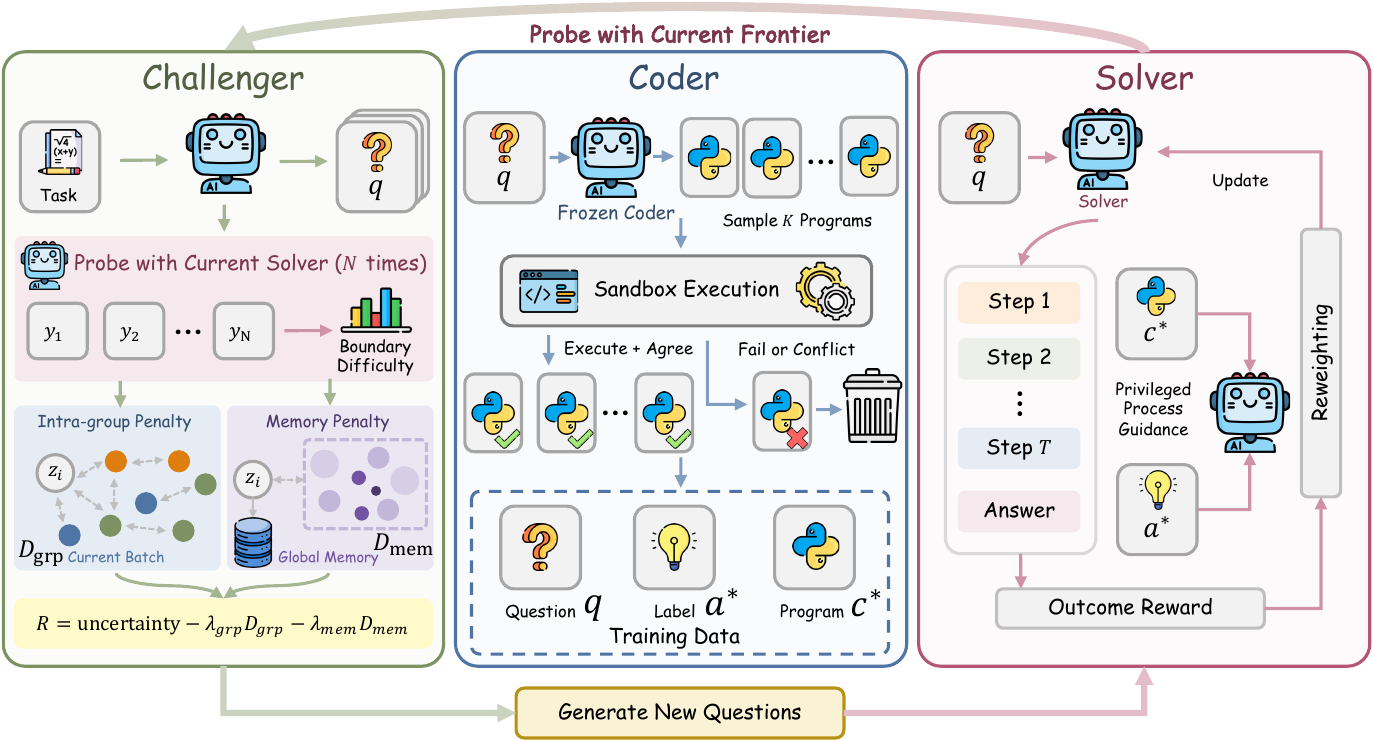}
\caption{\textbf{System architecture of \method{}.} 
(1) The \textbf{Challenger} generates boundary questions balanced by difficulty and code diversity. 
(2) A frozen \textbf{Coder} executes candidate programs in a sandbox to construct verified anchors $(q, a^\star, c^\star)$ via execution consensus. 
(3) The \textbf{Solver} learns step-by-step reasoning via GRPO supervised by the terminal reward $a^\star$ and privileged step reweighting from program $c^\star$.}
\label{fig:overview}
\vspace{-2mm}
\end{figure*}

\method{} coordinates three complementary roles: a \textbf{Challenger} $Q_\theta$ that generates novel mathematical questions, a frozen \textbf{Coder} that converts each synthesized question into an executable anchor, and a \textbf{Solver} $S_\phi$ that learns step-by-step reasoning through reinforcement learning (Figure~\ref{fig:overview}). All roles are instantiated from the same base language model.

The core principle of \method{} is that \textbf{an executable program, rather than natural-language question text, is the canonical representation of a synthesized problem}. Representing problems as executable code unlocks three distinct training signals: deterministic execution provides invariant gold labels for outcome verification; code inspection yields privileged context to guide step-by-step reasoning; and program embeddings define semantic distance metrics to enforce curriculum diversity.

\subsection{Executable Anchors}
\label{sec:anchor}

To resolve the gradient inversion problem documented in \secref{sec:pilot}, \method{} establishes an \textbf{executable anchor} as the ground truth for every synthetic task. Given a candidate question $q$, the frozen Coder samples $K$ independent Python programs $\{c_1, \dots, c_K\}$. Each program is executed in an isolated sandbox environment. A question is considered verified if at least $m$ independent programs execute successfully and agree on the same answer:
\begin{equation}
a^\star(q) = \operatorname{mode}\bigl(\{ \operatorname{exec}(c_k) \mid \operatorname{exec}(c_k) \neq \bot \}\bigr).
\end{equation}
We define $a^\star(q)$ as the \textbf{anchor label} and the shortest program yielding this output as the \textbf{anchor program} $c^\star(q)$. Questions that fail this consensus check, whether due to conflicting outputs or runtime exceptions, are discarded. Surviving problems form verified triplets $(q, a^\star, c^\star)$, where $q$ is the task prompt, $a^\star$ is the verifiable label, and $c^\star$ provides privileged algorithmic context during optimization. The Coder prompt is provided in Appendix~\ref{app:prompts} (Figure~\ref{fig:prompt_coder}).

This anchoring mechanism provides two key guarantees. First, it ensures strict verifiability: $a^\star$ is derived through deterministic computation rather than stochastic sampling, creating a stationary reward target that remains independent of the Solver's evolving policy. Second, consensus across independent code implementations substantially reduces correlated errors, preventing the label degradation that compromises ungrounded self-play.

\subsection{Challenger: Curriculum via Difficulty and Diversity}
\label{sec:challenger}

The Challenger policy $Q_\theta$ is trained via GRPO to construct mathematical problems that target the Solver's current competence boundary while maintaining curriculum diversity. The Challenger is conditioned on structured task descriptors to balance coverage across mathematical sub-domains. The full Challenger prompt is provided in Appendix~\ref{app:prompts} (Figure~\ref{fig:prompt_challenger}).

\paragraph{Uncertainty Reward.}
To calibrate task difficulty, the current Solver $S_\phi$ is sampled $N$ times on a generated question $q_i$. Unlike the ungrounded consensus rate $s(q)$, its success rate $s_i$ is measured directly against the anchor label $a^\star(q_i)$:
\begin{equation}
s_i = \frac{1}{N} \sum_{k=1}^N \mathbbm{1}\!\left[\, y_k \equiv a^\star(q_i) \,\right].
\end{equation}
The uncertainty reward favors boundary problems at the Solver's learning frontier ($s_i \approx 0.5$):
\begin{equation}
R_{\mathrm{unc}}(q_i) = \min(s_i,\, 1 - s_i) = \frac{1}{2}\bigl(1 - |2s_i - 1|\bigr).
\label{eq:uncertainty}
\end{equation}
Because uncertainty is evaluated against the grounded anchor $a^\star$ rather than unverified consensus, the Challenger is not rewarded for generating ill-posed questions or problems that exploit systematic Solver errors.

\paragraph{Code Diversity Penalty.}
Surface-text metrics (such as BLEU or $n$-gram matching) are easily circumvented by superficial rephrasing. Because the anchor program encapsulates the underlying algorithmic logic, we compute structural diversity directly over code embeddings. Let $z_i \in \mathbb{R}^d$ denote the $\ell_2$-normalized embedding of the anchor program $c^\star(q_i)$ produced by a frozen code encoder. We define a diversity penalty over a reference set $\mathcal{Z}$:
\begin{equation}
\mathcal{D}(z_i; \mathcal{Z}) = \log \Biggl( 1 + \sum_{z_j \in \mathcal{Z}} \exp \biggl( \frac{\langle z_i, z_j \rangle - 1}{\tau} \biggr) \Biggr),
\label{eq:diversity_kernel}
\end{equation}
where $\tau > 0$ is a temperature hyperparameter. This penalty reflects representation density in embedding space, approaching zero for unique algorithmic structures and growing as similar code patterns accumulate.

We deploy this penalty at two levels. An intra-group penalty $\mathcal{D}_{\mathrm{grp}} = \mathcal{D}(z_i; \{z_j\}_{j \neq i})$ is evaluated across completions within the active GRPO prompt group, penalizing redundant templates within a single optimization step. Concurrently, a memory penalty $\mathcal{D}_{\mathrm{mem}} = \mathcal{D}(z_i; \operatorname{TopK}(M, z_i))$ is computed against the $k_{\mathrm{mem}}$ nearest neighbors retrieved from an external memory bank $M$. The memory bank stores anchor representations of boundary problems ($0 < s_i < 1$) discovered across previous iterations, preventing the Challenger from repeatedly proposing already-mastered task categories.

\paragraph{Challenger Objective.}
The total reward for a valid question balances boundary difficulty against structural novelty:
\begin{equation}
R(q_i) = R_{\mathrm{unc}}(q_i) - \lambda_{\mathrm{grp}} \mathcal{D}_{\mathrm{grp}} - \lambda_{\mathrm{mem}} \mathcal{D}_{\mathrm{mem}},
\label{eq:challenger_reward}
\end{equation}
where $\lambda_{\mathrm{grp}}$ and $\lambda_{\mathrm{mem}}$ are scalar weights. Generations that violate formatting constraints or fail execution consensus receive a constant truncation penalty and are discarded.

\subsection{Solver: Verifiable RL with Privileged Step Reweighting}
\label{sec:solver}

The Solver $S_\phi$ is trained on anchor-verified triplets $(q, a^\star, c^\star)$ to acquire robust step-by-step reasoning capabilities. At test time, the Solver encounters only the question $q$. During training, however, the anchor program provides privileged information to guide credit assignment across long reasoning chains.

\paragraph{Outcome Verification.}
At the trajectory level, we compute the standard sequence advantage $A$ via GRPO using a binary terminal reward:
\begin{equation}
r(y) = \mathbbm{1}\!\left[\, \operatorname{box}(y) \equiv a^\star(q) \,\right],
\end{equation}
where $\operatorname{box}(y)$ extracts the final answer from the reasoning chain $y$. The Solver system prompt is provided in Appendix~\ref{app:prompts} (Figure~\ref{fig:prompt_solver}).

\paragraph{Privileged Step Reweighting.}
Sparse binary rewards make it difficult to determine which intermediate steps caused a solution to succeed or fail. Rather than training a separate process reward model, we instantiate a \textbf{privileged teacher} by prompting the Solver model with the verified anchor program and execution outcome. Let $P_S(y_t \mid q, y_{<t})$ denote the unassisted student policy evaluated on the raw question, and let $P_T(y_t \mid q, c^\star, a^\star, y_{<t})$ denote the privileged teacher evaluating the same sequence with the anchor program prepended; the exact context template is provided in Appendix~\ref{app:prompts} (Figure~\ref{fig:prompt_teacher}). We use the token-level log-probability difference between teacher and student to reweight step advantages:
\begin{equation}
\delta_t = \operatorname{sg}\!\bigl[ \log P_T(y_t) - \log P_S(y_t) \bigr],
\end{equation}
\begin{equation}
w_t = \exp\!\bigl( \operatorname{sign}(A) \cdot \delta_t \bigr),
\end{equation}
where $\operatorname{sg}[\cdot]$ denotes the stop-gradient operator. The modulated token-level advantage $\hat{A}_t$ is then defined as:
\begin{equation}
\hat{A}_t = A \cdot \Bigl[ (1 - \alpha) + \alpha \, \operatorname{clip}(w_t,\, 1 - \epsilon,\, 1 + \epsilon) \Bigr],
\label{eq:advantage_reweight}
\end{equation}
with interpolation weight $\alpha \in [0, 1]$ and clipping parameter $\epsilon > 0$.

This reweighting strategy offers two practical guarantees. First, because the scaling factor in \eqref{eq:advantage_reweight} is strictly positive, the sign of the original advantage is preserved ($\operatorname{sign}(\hat{A}_t) \equiv \operatorname{sign}(A)$). Privileged information modulates step magnitude, but cannot turn an incorrect rollout into a positively rewarded one, leaving terminal verifiability intact. Second, it provides clear credit assignment: for successful trajectories ($A > 0$), steps that align with the verified code receive higher positive reinforcement; for failed trajectories ($A < 0$), steps where the student deviates from the teacher's grounded reasoning absorb most of the penalty.

\subsection{Alternating Training Loop}
\label{sec:loop}

\method{} orchestrates these components through an alternating training schedule. In each iteration, the Challenger generates candidate questions, which the frozen Coder converts into executable programs, verifies through execution, and packages into canonical triplets $(q, a^\star, c^\star)$. The Solver is updated for $T_S$ optimization steps using the step-reweighted objective in \eqref{eq:advantage_reweight}. Subsequently, the Challenger is updated for $T_C$ steps against the renewed Solver, optimized via \eqref{eq:challenger_reward}. Anchors from discovered frontier problems are added to the memory bank $M$ to maintain curriculum novelty across rounds. The complete procedure is summarized in \Algref{alg:ace} in the appendix. Grounding verification in deterministic code execution and steering curriculum progression via code diversity allow \method{} to drive autonomous reasoning improvements without external human annotation.
\begin{table*}[t]
\centering
\small
\caption{Comprehensive results on mathematical reasoning benchmarks. We compare each base model against Absolute Zero~\citep{zhao2026absolute}, R-Zero~\citep{huang2025r}, Socratic-Zero~\citep{wang2025socratic}, and our method, \method{}. The highest average performance is highlighted in \textbf{bold}.}
\label{tab:final_main_results}
\scalebox{0.9}{
\begin{tabular}{@{}l>{\columncolor{gray!15}}cccccccc@{}}
\toprule
\textbf{Method} & \textbf{Avg.} & \textbf{AMC} & \textbf{Minerva} & \textbf{MATH} & \textbf{GSM8K} & \textbf{Olympiad} & \textbf{AIME25} & \textbf{AIME24}\\
\midrule
\multicolumn{8}{@{}l}{\textit{Qwen3-4B-Base}} \\
\quad Base     & 43.66 & 46.02 & 41.54 & 74.80 & 87.64 & 40.44 & 7.29 & 7.92\\
\quad Absolute Zero & 45.21 & 49.69 & 41.91 & 74.40 & 88.55 & 40.44 & 10.94 & 10.52 \\
\quad Socratic-Zero & 45.42 & 49.45 & 43.38 & 73.80 & 91.13 & 40.59 & 11.35 & 8.23 \\
\quad R-Zero  & 46.82 & 55.00 & 45.96 & 75.20 & 90.90 & 41.33 & 7.50 & 11.88\\
\textbf{\quad \method{}} & \textbf{48.89} & 57.50 & 47.43 & 75.80 & 91.74 & 42.07 & 14.48 & 13.23\\
\midrule
\multicolumn{8}{@{}l}{\textit{Qwen3-8B-Base}} \\
\quad Base  & 47.72 & 55.47 & 47.43 & 71.80 & 92.57 & 39.26 & 13.44 & 14.06 \\
\quad Absolute Zero & 50.76 & 57.27 & 51.47 & 79.40 & 93.33 & 43.85 & 15.10 & 14.90 \\
\quad Socratic-Zero & 50.40 & 57.81 & 53.68 & 79.40 & 93.71 & 44.74 & 11.35 & 12.08 \\
\quad R-Zero  & 51.16 & 59.06 & 52.21 & 79.20 & 93.71 & 45.48 & 13.33 & 15.10 \\

\textbf{\quad \method{}} & \textbf{52.14} & 59.61 & 56.99 & 79.00 & 93.78 & 44.15 & 15.62 & 15.83 \\
\midrule\midrule
\multicolumn{8}{@{}l}{\textit{OctoThinker-3B}} \\
\quad Base & 16.56 & 18.36 & 9.93 & 30.40 & 47.92 & 7.56 & 0.00 & 1.77 \\
\quad Absolute Zero & 21.24 & 16.02 & 15.07 & 42.80 & 62.02 & 9.78 & 0.00 & 3.02 \\
\quad Socratic-Zero & 23.15 & 22.58 & 15.81 & 44.20 & 69.37 & 10.07 & 0.00 & 0.00 \\
\quad R-Zero  & 23.07 & 14.92 & 20.96 & 42.40 & 70.36 & 11.26 & 0.00 & 1.56 \\
\textbf{\quad \method{}} & \textbf{23.91} & 24.77 & 17.65 & 42.60 & 68.54 & 11.41 & 0.00 & 2.40 \\
\midrule
\multicolumn{8}{@{}l}{\textit{OctoThinker-8B}} \\
\quad Base  & 28.69 & 32.27 & 27.57 & 45.20 & 71.57 & 17.04 & 3.85 & 3.33 \\
\quad Absolute Zero & 32.66 & 32.58 & 29.78 & 56.00 & 83.17 & 21.78 & 1.35 & 3.96 \\
\quad Socratic-Zero & 30.56 & 26.33 & 26.47 & 52.60 & 83.40 & 18.96 & 2.08 & 4.06 \\
\quad R-Zero  & 33.35 & 34.14 & 32.35 & 57.80 & 84.23 & 22.81 & 0.21 & 1.88 \\
\textbf{\quad \method{}} & \textbf{33.88} & 34.38 & 34.56 & 57.00 & 83.85 & 22.81 & 1.67 & 2.92 \\
\bottomrule
\end{tabular}}
\vspace{-3mm}
\end{table*}

\section{Experiments}
\label{sec:experiments}

We evaluate \method{} to answer four core research questions:
\begin{itemize}[leftmargin=*,noitemsep,topsep=1pt]
    \item \textbf{RQ1 (Mathematical Reasoning):} Does \method{} improve mathematical reasoning across model families and scales? (\S\ref{sec:rq1})
    \item \textbf{RQ2 (Generalization):} Do the reasoning capabilities generalize to non-mathematical domains? (\S\ref{sec:rq2})
    \item \textbf{RQ3 (Training Dynamics):} Does \method{} sustain stable co-evolution without training collapse? (\S\ref{sec:rq3})
    \item \textbf{RQ4 (Ablation \& Robustness):} How does each component contribute to performance, and is \method{} robust to variations in Coder capacity? (\S\ref{sec:rq4})
\end{itemize}

\subsection{Models and Training Details}
We instantiate all three roles from the same base model, covering two architectural lineages: Qwen3-4B/8B-Base~\citep{yang2025qwen3} and OctoThinker-3B/8B~\citep{wang2025octothinker}, both continually trained starting from Llama-3.1~\citep{grattafiori2024llama}. Unless otherwise specified, question generation and training configurations follow R-Zero~\citep{huang2025r}, implemented in the Swift codebase~\citep{zhao2025swift}. Both policies use a constant learning rate of $1 \times 10^{-6}$ and a global batch size of $64$. Co-evolution runs for $R=5$ rounds: the Challenger generates $|\mathcal{Q}|=8{,}000$ candidates per round, verified by the frozen Coder via execution consensus over $K=8$ sampled programs ($m=4$); the Solver is updated for $T_S=15$ steps with $G=4$ rollouts per question and privileged step reweighting ($\alpha=0.5$, $\epsilon=0.2$); the Challenger is then updated for $T_C=5$ steps, with $N=8$ Solver samples per question, $\lambda_{\mathrm{grp}}=\lambda_{\mathrm{mem}}=0.1$, $\tau=0.1$, and $k_{\mathrm{mem}}=256$. For evaluation, we adopt the General-Reasoner protocol~\citep{ma2026general} and report accuracy on held-out test sets. 

\subsection{RQ1: Mathematical Reasoning}
\label{sec:rq1}

To evaluate whether \method{} improves mathematical reasoning across different model scales and architectures, we compare it against base models and existing self-evolving baselines in Table~\ref{tab:final_main_results}. 
As shown in Table~\ref{tab:final_main_results}, \method{} achieves the highest average accuracy across all four evaluated backbones, reaching 48.89\% and 52.14\% on Qwen3-4B/8B, and 23.91\% and 33.88\% on OctoThinker-3B/8B. 
Gains are often largest on competition-level benchmarks. On Qwen3-4B-Base, \method{} scores 14.48\% on AIME25 and 13.23\% on AIME24, compared to 7.50\% and 11.88\% for R-Zero. On OctoThinker-3B, it improves AMC from 14.92\% (R-Zero) to 24.77\%. 
These results suggest that grounding rewards in code execution provides more dependable supervision than majority voting.

\subsection{RQ2: General-Domain Reasoning}
\label{sec:rq2}
To investigate whether the reasoning capabilities cultivated via code-grounded self-evolution transfer beyond pure mathematics to broader cognitive domains, we evaluate all models on three diverse general-reasoning benchmarks: SuperGPQA, MMLU-Pro, and BBEH (Table~\ref{tab:general_domain_results}). 
Across both model families and parameter scales, \method{} consistently matches or outperforms the base models and all self-evolving baselines, achieving the highest overall average on three out of four backbones (30.73\% on Qwen3-4B, 34.46\% on Qwen3-8B, and 19.09\% on OctoThinker-8B).
The gains are especially large on BBEH, a benchmark of deliberately hard reasoning tasks: \method{} improves over the base model on all four backbones, raising Qwen3-4B from 7.57\% to 10.20\% and OctoThinker-8B from 2.81\% to 6.84\%.
These results suggest that the reasoning skills learned by the Solver are not confined to mathematics: they also transfer to broader, multi-disciplinary reasoning tasks.

\begin{table}[t]
\centering
\small
\setlength{\tabcolsep}{1.5mm}
\caption{Results on general-domain reasoning benchmarks. The table compares the base model, Absolute Zero~\citep{zhao2026absolute}, R-Zero~\citep{huang2025r}, Socratic-Zero~\citep{wang2025socratic}, and our method, \method{}. The highest average performance is highlighted in \textbf{bold}.}
\label{tab:general_domain_results}
\resizebox{\columnwidth}{!}{
\begin{tabular}{@{}l>{\columncolor{gray!15}}cccc@{}}
\toprule
\textbf{Method} & \textbf{Overall Avg.} &  \textbf{SuperGPQA} & \textbf{MMLU-Pro} & \textbf{BBEH} \\
\midrule
\multicolumn{5}{@{}l}{\textit{Qwen3-4B-Base}} \\
\quad Base & 26.34 & 20.88 & 50.58 & 7.57 \\
\quad Absolute Zero & 29.34 & 26.47 & 52.84 & 8.72 \\
\quad R-Zero & 30.19 & 27.05 & 53.82 & 9.69 \\
\quad Socratic-Zero & 28.92 & 25.68 & 52.60 & 8.47 \\
\textbf{\quad \method{}} & 30.73 & 27.60 & 54.39 & 10.20 \\
\midrule[0.5pt]
\multicolumn{5}{@{}l}{\textit{Qwen3-8B-Base}} \\
\quad Base & 31.98 & 28.33 & 58.97 & 8.63 \\
\quad Absolute Zero & 33.79 & 30.25 & 60.01 & 11.11 \\
\quad R-Zero & 34.08 & 30.54 & 60.69 & 11.02 \\
\quad Socratic-Zero & 32.90 & 29.61 & 59.23 & 9.85 \\
\textbf{\quad \method{}} & 34.46 & 31.20 & 61.24 & 10.93 \\
\midrule\midrule
\multicolumn{5}{@{}l}{\textit{OctoThinker-3B}} \\
\quad Base & 5.56 & 5.59 & 9.28 & 1.79 \\
\quad Absolute Zero & 9.67 & 6.76 & 16.82 & 5.44\\
\quad R-Zero & 8.79 & 7.92 & 13.84 & 4.62 \\
\quad Socratic-Zero & 7.89 & 7.48 & 12.34 & 3.85 \\
\textbf{\quad \method{}} & 9.23 & 8.01 & 14.74 & 4.93 \\
\midrule[0.5pt]
\multicolumn{5}{@{}l}{\textit{OctoThinker-8B}} \\
\quad Base & 14.94 & 14.15 & 27.85 & 2.81 \\
\quad Absolute Zero & 18.04 & 16.97 & 31.32 & 5.82 \\
\quad R-Zero & 18.64 & 17.33 & 32.58 & 6.02 \\
\quad Socratic-Zero & 16.81 & 16.38 & 29.70 & 4.36 \\
\textbf{\quad \method{}} & 19.09 & 17.39 & 33.03 & 6.84 \\
\bottomrule
\end{tabular}}
\vspace{-2mm}
\end{table}

\subsection{RQ3: Training Dynamics and Stability}
\label{sec:rq3}

\begin{figure}[t]
\centering
\includegraphics[width=\linewidth]{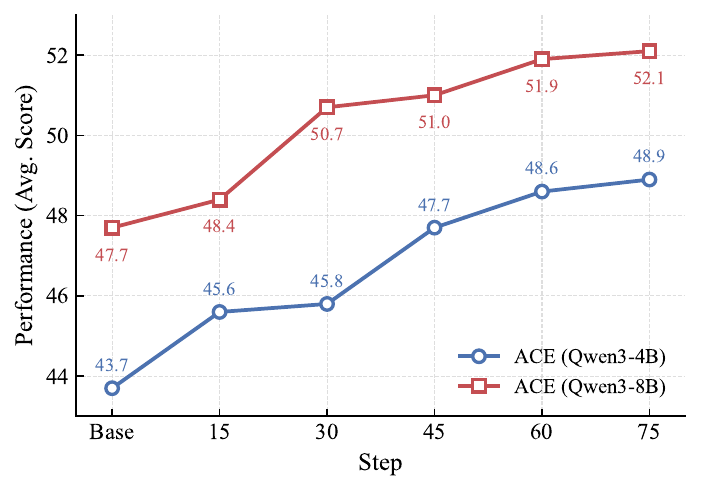}
\caption{Performance trajectories of \method{} on Qwen3-4B/8B-Base. Math Avg. accuracy of Solver checkpoints, evaluated every 15 steps over five co-evolution rounds.}
\label{fig:dynamics}
\vspace{-2mm}
\end{figure}

To examine whether \method{} can maintain stable multi-round co-evolution without encountering the training instability often associated with ungrounded pseudo-labeling, we track performance trajectories across training steps (Figure~\ref{fig:dynamics}). As shown, both Qwen3-4B and Qwen3-8B demonstrate steady improvements throughout training, advancing from 43.7\% to 48.9\% and 47.7\% to 52.1\%, respectively, without evident signs of collapse. This stands in contrast to majority-vote self-play, where accuracy can fluctuate or degrade across iterations~\citep{huang2025r}, suggesting that anchoring verification in deterministic code execution helps mitigate the risk of accumulated label noise on boundary problems and supports more resilient self-play dynamics.

\subsection{RQ4: Ablations and Robustness}
\label{sec:rq4}

\begin{table}[t]
\centering
\small
\setlength{\tabcolsep}{6pt}
\caption{Ablation analysis on Qwen3-4B-Base. We report 7-benchmark \textbf{Math Avg.} and 3-benchmark \textbf{General Avg.} (SuperGPQA, MMLU-Pro, BBEH).}
\label{tab:ablation}
\resizebox{\columnwidth}{!}{%
\begin{tabular}{lcc}
\toprule
\textbf{Variant} & \textbf{Math Avg.} & \textbf{General Avg.} \\
\midrule
\textbf{\method{} (Full)} & \textbf{48.89} & \textbf{30.73} \\
\midrule
\multicolumn{3}{l}{\textit{Executable Anchors}} \\
\quad w/o Code Anchor & 46.12 & 29.25 \\
\quad w/o Consensus ($K=1$) & 47.45 & 29.80 \\
\quad Single Exec ($m=1$) & 47.80 & 30.05 \\
\midrule
\multicolumn{3}{l}{\textit{Privileged Step Reweighting}} \\
\quad w/o Step Reweighting ($\alpha = 0$) & 47.72 & 30.12 \\
\midrule
\multicolumn{3}{l}{\textit{Curriculum Diversity}} \\
\quad w/o Group Penalty ($\lambda_{\text{grp}}=0$) & 48.05 & 30.22 \\
\quad w/o Memory Penalty ($\lambda_{\text{mem}}=0$) & 47.90 & 30.18 \\
\quad w/ BLEU Penalty & 47.38 & 29.85 \\
\midrule
\multicolumn{3}{l}{\textit{Coder Variations}} \\
\quad Coder: \texttt{Qwen2.5-Coder-1.5B} & 48.20 & 30.35 \\
\quad Coder: \texttt{Qwen2.5-Coder-7B} & 49.15 & 30.91 \\
\quad Coder: Co-evolving & 47.60 & 29.92 \\
\bottomrule
\end{tabular}}
\vspace{-2mm}
\end{table}

To understand the contribution of each design component in \method{} and examine its sensitivity to the Coder role, we conduct ablation experiments on \texttt{Qwen3-4B-Base} across both mathematical and general reasoning tasks, as reported in Table~\ref{tab:ablation}. 
Replacing programmatic anchors with ungrounded Solver majority voting (\textit{w/o Code Anchor}) leads to the most notable performance decrease, lowering Math Avg. from 48.89\% to 46.12\% and General Avg. from 30.73\% to 29.25\%, while removing consensus filtering ($K=1$) or relaxing the agreement requirement ($m=1$) also moderately hurts accuracy. 
In parallel, removing privileged step guidance ($\alpha=0$) degrades performance across both domains, indicating that leveraging the verified program for intermediate token reweighting provides useful process supervision during reinforcement learning. 
Regarding curriculum exploration, disabling the intra-group or memory code diversity penalties causes slight performance drops, and substituting code embeddings with surface-level BLEU penalties also underperforms, suggesting that syntactic code representations capture structural task novelty better than lexical patterns. 
Finally, evaluating Coder configurations shows that downscaling to a 1.5B Coder incurs only a modest reduction (48.20\% vs. 48.89\%), whereas updating the Coder dynamically yields lower performance compared to keeping it frozen. 
Overall, these findings suggest that executable verification serves as the primary anchor for stable self-evolution, with process guidance and code diversity offering complementary benefits, while the framework remains reasonably robust to variations in Coder capacity.
\section{Related Work}
\label{sec:related_work}

\subsection{Self-Evolving Reasoning}
\label{sec:related:self_evolving}

Recent work has increasingly explored self-improving reasoning with reduced dependence on human-curated supervision, including bootstrapping on model-generated reasoning traces, self-generated feedback, iterative self-play, and curriculum construction \citep{zelikman2022star,chen2024self,yuan2024self,zelikman2024quiet}. More recent approaches further allow models to generate their own training tasks and adapt them to the evolving capability of the learner, including executable-environment self-play and Challenger--Solver-style co-evolution \citep{zhao2026absolute,huang2025r,peng2026sage,yu2026chase}. Together, these studies move toward increasingly autonomous learning loops in which both supervision and training data are generated during learning. Our work follows this self-evolving paradigm, but focuses on making supervision for self-generated natural-language problems externally grounded: rather than relying on the evolving Solver's own consensus, \method{} constructs executable anchors that provide stable training signals throughout co-evolution.

\subsection{Consensus and Execution-Grounded Verification}
\label{sec:related:verification}

A complementary line of work studies how sampling, verification, and external computation can improve reasoning reliability. Self-consistency, Best-of-$N$, verifier-guided search, and broader test-time scaling methods select or aggregate multiple candidate solutions using agreement or learned evaluators \citep{wang2022self,cobbe2021training,lightman2024let,snell2024scaling,brown2024large}, while program-aided reasoning and execution-based verification ground reasoning in external computation rather than model confidence alone \citep{gao2023pal,chen2022program,shi2022natural,zhou2024solving,gou2024tora}. Recent work has also begun to incorporate such verification signals into reinforcement learning and self-training, using model consensus, tools, or executable checks to construct stronger supervision \citep{zuo2026ttrl,li2025torl,liao2026tool}. \method{} combines these perspectives in a self-evolving training setting: executable programs are used not merely for inference-time selection but also as reusable anchors for verified labels, privileged step reweighting, and solution-structure-aware diversity.

\section{Conclusion}
\label{sec:conclusion}

In this work, we showed that majority-vote self-evolution fails on difficult boundary problems and risks reinforcing model errors. To address this issue, we proposed Anchored Co-Evolution (\method{}), which grounds self-play in deterministic code execution instead of model consensus. \method{} uses a single synthesized Python program in three complementary ways: providing verified outcome labels, guiding intermediate reasoning steps via privileged step reweighting, and promoting curriculum diversity through code embeddings. Across four backbones, \method{} achieves the highest average accuracy on mathematical benchmarks, with these reasoning gains transferring effectively to non-mathematical domains, supported by stable multi-round improvements. These results demonstrate that deterministic code execution provides a practical and dependable foundation for self-evolving reasoning without human supervision.

\section*{Limitations}
While ACE demonstrates steady improvements across multi-round self-evolution, several natural boundaries remain. First, because verification is grounded in deterministic code execution, the framework naturally assumes problems can be formalized programmatically; extending execution-anchored self-play to purely subjective or open-ended tasks remains an open challenge. Second, sampling and executing programs within isolated sandboxes introduces practical runtime and timeout-handling overhead, although it incurs no external API query costs. Finally, constrained by the substantial computational budget of multi-round co-evolution reinforcement learning, our empirical evaluation is currently limited to backbones up to 8B parameters; extending ACE to ultra-large model regimes (e.g., 70B+) remains promising future work.


\bibliography{custom}

@article{zelikman2024quiet,
  title   = {Quiet-star: Language models can teach themselves to think before speaking},
  author  = {Zelikman, Eric and Harik, Georges and Shao, Yijia and Jayasiri, Varuna and Haber, Nick and Goodman, Noah D},
  journal = {arXiv preprint arXiv:2403.09629},
  year    = {2024}
}

@article{brown2024large,
  title   = {Large language monkeys: Scaling inference compute with repeated sampling},
  author  = {Brown, Bradley and Juravsky, Jordan and Ehrlich, Ryan and Clark, Ronald and Le, Quoc V and R{\'e}, Christopher and Mirhoseini, Azalia},
  journal = {arXiv preprint arXiv:2407.21787},
  year    = {2024}
}

@article{huang2025r,
  title   = {R-zero: Self-evolving reasoning llm from zero data},
  author  = {Huang, Chengsong and Yu, Wenhao and Wang, Xiaoyang and Zhang, Hongming and Li, Zongxia and Li, Ruosen and Huang, Jiaxin and Mi, Haitao and Yu, Dong},
  journal = {arXiv preprint arXiv:2508.05004},
  year    = {2025}
}

@article{shao2024deepseekmath,
  title   = {Deepseekmath: Pushing the limits of mathematical reasoning in open language models},
  author  = {Shao, Zhihong and Wang, Peiyi and Zhu, Qihao and Xu, Runxin and Song, Junxiao and Bi, Xiao and Zhang, Haowei and Zhang, Mingchuan and Li, YK and Wu, Yang and others},
  journal = {arXiv preprint arXiv:2402.03300},
  year    = {2024}
}

@article{zelikman2022star,
  title   = {Star: Bootstrapping reasoning with reasoning},
  author  = {Zelikman, Eric and Wu, Yuhuai and Mu, Jesse and Goodman, Noah},
  journal = {Advances in Neural Information Processing Systems},
  volume  = {35},
  pages   = {15476--15488},
  year    = {2022}
}

@article{chen2024self,
  title   = {Self-play fine-tuning converts weak language models to strong language models},
  author  = {Chen, Zixiang and Deng, Yihe and Yuan, Huizhuo and Ji, Kaixuan and Gu, Quanquan},
  journal = {arXiv preprint arXiv:2401.01335},
  year    = {2024}
}

@article{yuan2024self,
  title   = {Self-rewarding language models},
  author  = {Yuan, Weizhe and Pang, Richard Yuanzhe and Cho, Kyunghyun and Li, Xian and Sukhbaatar, Sainbayar and Xu, Jing and Weston, Jason},
  journal = {arXiv preprint arXiv:2401.10020},
  year    = {2024}
}

@article{zhao2026absolute,
  title   = {Absolute zero: Reinforced self-play reasoning with zero data},
  author  = {Zhao, Andrew and Wu, Yiran and Wu, Tong and Xu, Quentin and Yue, Yang and Lin, Matthieu and Wang, Shenzhi and Wu, Qingyun and Zheng, Zilong and Huang, Gao},
  journal = {Advances in Neural Information Processing Systems},
  volume  = {38},
  pages   = {105816--105879},
  year    = {2026}
}

@article{peng2026sage,
  title   = {Sage: Multi-agent self-evolution for llm reasoning},
  author  = {Peng, Yulin and Zhu, Xinxin and Wei, Chenxing and Zeng, Nianbo and Wang, Leilei and He, Ying Tiffany and Yu, F Richard},
  journal = {arXiv preprint arXiv:2603.15255},
  year    = {2026}
}

@article{yu2026chase,
  title   = {The Chase Is the Curriculum, the Capture Anchors the Credit: Pursuit-Evasion Self-Play for Zero-Data LLM Reasoning},
  author  = {Yu, Jing and Chen, Shengchao and Tan, Yiyun},
  journal = {arXiv preprint arXiv:2608.21871},
  year    = {2026}
}

@article{wang2022self,
  title   = {Self-consistency improves chain of thought reasoning in language models},
  author  = {Wang, Xuezhi and Wei, Jason and Schuurmans, Dale and Le, Quoc and Chi, Ed and Narang, Sharan and Chowdhery, Aakanksha and Zhou, Denny},
  journal = {arXiv preprint arXiv:2203.11171},
  year    = {2022}
}

@article{cobbe2021training,
  title   = {Training verifiers to solve math word problems},
  author  = {Cobbe, Karl and Kosaraju, Vineet and Bavarian, Mohammad and Chen, Mark and Jun, Heewoo and Kaiser, Lukasz and Plappert, Matthias and Tworek, Jerry and Hilton, Jacob and Nakano, Reiichiro and others},
  journal = {arXiv preprint arXiv:2110.14168},
  year    = {2021}
}

@inproceedings{lightman2024let,
  title     = {Let's verify step by step},
  author    = {Lightman, Hunter and Kosaraju, Vineet and Burda, Yuri and Edwards, Harrison and Baker, Bowen and Lee, Teddy and Leike, Jan and Schulman, John and Sutskever, Ilya and Cobbe, Karl},
  booktitle = {International Conference on Learning Representations},
  volume    = {2024},
  pages     = {39578--39601},
  year      = {2024}
}

@article{snell2024scaling,
  title   = {Scaling llm test-time compute optimally can be more effective than scaling model parameters},
  author  = {Snell, Charlie and Lee, Jaehoon and Xu, Kelvin and Kumar, Aviral},
  journal = {arXiv preprint arXiv:2408.03314},
  year    = {2024}
}

@article{zuo2026ttrl,
  title   = {Ttrl: Test-time reinforcement learning},
  author  = {Zuo, Yuxin and Zhang, Kaiyan and Sheng, Li and Qu, Shang and Cui, Ganqu and Zhu, Xuekai and Li, Haozhan and Long, Xinwei and Hua, Ermo and Qi, Biqing and others},
  journal = {Advances in Neural Information Processing Systems},
  volume  = {38},
  pages   = {131459--131483},
  year    = {2026}
}

@inproceedings{gao2023pal,
  title        = {Pal: Program-aided language models},
  author       = {Gao, Luyu and Madaan, Aman and Zhou, Shuyan and Alon, Uri and Liu, Pengfei and Yang, Yiming and Callan, Jamie and Neubig, Graham},
  booktitle    = {International conference on machine learning},
  pages        = {10764--10799},
  year         = {2023},
  organization = {PMLR}
}

@article{chen2022program,
  title   = {Program of thoughts prompting: Disentangling computation from reasoning for numerical reasoning tasks},
  author  = {Chen, Wenhu and Ma, Xueguang and Wang, Xinyi and Cohen, William W},
  journal = {arXiv preprint arXiv:2211.12588},
  year    = {2022}
}

@inproceedings{shi2022natural,
  title     = {Natural language to code translation with execution},
  author    = {Shi, Freda and Fried, Daniel and Ghazvininejad, Marjan and Zettlemoyer, Luke and Wang, Sida I},
  booktitle = {Proceedings of the 2022 Conference on Empirical Methods in Natural Language Processing},
  pages     = {3533--3546},
  year      = {2022}
}

@inproceedings{zhou2024solving,
  title     = {Solving challenging math word problems using gpt-4 code interpreter with code-based self-verification},
  author    = {Zhou, Aojun and Wang, Ke and Lu, Zimu and Shi, Weikang and Luo, Sichun and Qin, Zipeng and Lu, Shaoqing and Jia, Anya and Song, Linqi and Zhan, Mingjie and others},
  booktitle = {International Conference on Learning Representations},
  volume    = {2024},
  pages     = {4468--4494},
  year      = {2024}
}

@inproceedings{gou2024tora,
  title     = {Tora: A tool-integrated reasoning agent for mathematical problem solving},
  author    = {Gou, Zhibin and Shao, Zhihong and Gong, Yeyun and Yang, Yujiu and Huang, Minlie and Duan, Nan and Chen, Weizhu and others},
  booktitle = {International Conference on Learning Representations},
  volume    = {2024},
  pages     = {48362--48395},
  year      = {2024}
}

@article{li2025torl,
  title   = {Torl: Scaling tool-integrated rl},
  author  = {Li, Xuefeng and Zou, Haoyang and Liu, Pengfei},
  journal = {arXiv preprint arXiv:2503.23383},
  year    = {2025}
}

@article{liao2026tool,
  title   = {Tool verification for test-time reinforcement learning},
  author  = {Liao, Ruotong and R{\"o}hrich, Nikolai and Wang, Xiaohan and Zhang, Yuhui and Samadzadeh, Yasaman and Tresp, Volker and Yeung-Levy, Serena},
  journal = {arXiv preprint arXiv:2603.02203},
  year    = {2026}
}

@article{lambert2024tulu,
  title   = {Tulu 3: Pushing frontiers in open language model post-training},
  author  = {Lambert, Nathan and Morrison, Jacob and Pyatkin, Valentina and Huang, Shengyi and Ivison, Hamish and Brahman, Faeze and Miranda, Lester James V and Liu, Alisa and Dziri, Nouha and Lyu, Shane and others},
  journal = {arXiv preprint arXiv:2411.15124},
  year    = {2024}
}

@article{guo2025deepseek,
  title     = {DeepSeek-R1 incentivizes reasoning in LLMs through reinforcement learning},
  author    = {Guo, Daya and Yang, Dejian and Zhang, Haowei and Song, Junxiao and Wang, Peiyi and Zhu, Qihao and Xu, Runxin and Zhang, Ruoyu and Ma, Shirong and Bi, Xiao and others},
  journal   = {Nature},
  volume    = {645},
  number    = {8081},
  pages     = {633--638},
  year      = {2025},
  publisher = {Nature Publishing Group UK London}
}

@article{yu2026dapo,
  title   = {Dapo: An open-source llm reinforcement learning system at scale},
  author  = {Yu, Qiying and Zhang, Zheng and Zhu, Ruofei and Yuan, Yufeng and Zuo, Xiaochen and Yue, Yu and Dai, Weinan and Fan, Tiantian and Liu, Gaohong and Liu, Lingjun and others},
  journal = {Advances in Neural Information Processing Systems},
  volume  = {38},
  pages   = {113222--113244},
  year    = {2026}
}

@inproceedings{wang2024math,
  title     = {Math-shepherd: Verify and reinforce llms step-by-step without human annotations},
  author    = {Wang, Peiyi and Li, Lei and Shao, Zhihong and Xu, Runxin and Dai, Damai and Li, Yifei and Chen, Deli and Wu, Yu and Sui, Zhifang},
  booktitle = {Proceedings of the 62nd Annual Meeting of the Association for Computational Linguistics (Volume 1: Long Papers)},
  pages     = {9426--9439},
  year      = {2024}
}

@article{cui2025process,
  title   = {Process reinforcement through implicit rewards},
  author  = {Cui, Ganqu and Yuan, Lifan and Wang, Zefan and Wang, Hanbin and Zhang, Yuchen and Chen, Jiacheng and Li, Wendi and He, Bingxiang and Fan, Yuchen and Yu, Tianyu and others},
  journal = {arXiv preprint arXiv:2502.01456},
  year    = {2025}
}

@article{guo2020graphcodebert,
  title   = {Graphcodebert: Pre-training code representations with data flow},
  author  = {Guo, Daya and Ren, Shuo and Lu, Shuai and Feng, Zhangyin and Tang, Duyu and Liu, Shujie and Zhou, Long and Duan, Nan and Svyatkovskiy, Alexey and Fu, Shengyu and others},
  journal = {arXiv preprint arXiv:2009.08366},
  year    = {2020}
}

@inproceedings{guo2022unixcoder,
  title     = {Unixcoder: Unified cross-modal pre-training for code representation},
  author    = {Guo, Daya and Lu, Shuai and Duan, Nan and Wang, Yanlin and Zhou, Ming and Yin, Jian},
  booktitle = {Proceedings of the 60th Annual Meeting of the Association for Computational Linguistics (Volume 1: Long Papers)},
  pages     = {7212--7225},
  year      = {2022}
}

@article{wang2025socratic,
  title   = {Socratic-zero: Bootstrapping reasoning via data-free agent co-evolution},
  author  = {Wang, Shaobo and Jiao, Zhengbo and Zhang, Zifan and Peng, Yilang and Ze, Xu and Yang, Boyu and Wang, Wei and Wei, Hu and Zhang, Linfeng},
  journal = {arXiv preprint arXiv:2509.24726},
  year    = {2025}
}

@article{yang2025qwen3,
  title   = {Qwen3 technical report},
  author  = {Yang, An and Li, Anfeng and Yang, Baosong and Zhang, Beichen and Hui, Binyuan and Zheng, Bo and Yu, Bowen and Gao, Chang and Huang, Chengen and Lv, Chenxu and others},
  journal = {arXiv preprint arXiv:2505.09388},
  year    = {2025}
}

@article{wang2025octothinker,
  title   = {Octothinker: Mid-training incentivizes reinforcement learning scaling},
  author  = {Wang, Zengzhi and Zhou, Fan and Li, Xuefeng and Liu, Pengfei},
  journal = {arXiv preprint arXiv:2506.20512},
  year    = {2025}
}

@article{grattafiori2024llama,
  title   = {The llama 3 herd of models},
  author  = {Grattafiori, Aaron and Dubey, Abhimanyu and Jauhri, Abhinav and Pandey, Abhinav and Kadian, Abhishek and Al-Dahle, Ahmad and Letman, Aiesha and Mathur, Akhil and Schelten, Alan and Vaughan, Alex and others},
  journal = {arXiv preprint arXiv:2407.21783},
  year    = {2024}
}

@article{ma2026general,
  title   = {General-reasoner: Advancing llm reasoning across all domains},
  author  = {Ma, Xueguang and Liu, Qian and Jiang, Dongfu and Zhang, Ge and Ma, Zejun and Chen, Wenhu},
  journal = {Advances in Neural Information Processing Systems},
  volume  = {38},
  pages   = {56596--56618},
  year    = {2026}
}

@inproceedings{zhao2025swift,
  title     = {Swift: a scalable lightweight infrastructure for fine-tuning},
  author    = {Zhao, Yuze and Huang, Jintao and Hu, Jinghan and Wang, Xingjun and Mao, Yunlin and Zhang, Daoze and Jiang, Zeyinzi and Wu, Zhikai and Ai, Baole and Wang, Ang and others},
  booktitle = {Proceedings of the AAAI Conference on Artificial Intelligence},
  volume    = {39},
  number    = {28},
  pages     = {29733--29735},
  year      = {2025}
}

@article{lewkowycz2022solving,
  title   = {Solving quantitative reasoning problems with language models},
  author  = {Lewkowycz, Aitor and Andreassen, Anders and Dohan, David and Dyer, Ethan and Michalewski, Henryk and Ramasesh, Vinay and Slone, Ambrose and Anil, Cem and Schlag, Imanol and Gutman-Solo, Theo and others},
  journal = {Advances in neural information processing systems},
  volume  = {35},
  pages   = {3843--3857},
  year    = {2022}
}

@article{hendrycks2021measuring,
  title   = {Measuring mathematical problem solving with the math dataset},
  author  = {Hendrycks, Dan and Burns, Collin and Kadavath, Saurav and Arora, Akul and Basart, Steven and Tang, Eric and Song, Dawn and Steinhardt, Jacob},
  journal = {arXiv preprint arXiv:2103.03874},
  year    = {2021}
}

@inproceedings{he2024olympiadbench,
  title     = {Olympiadbench: A challenging benchmark for promoting agi with olympiad-level bilingual multimodal scientific problems},
  author    = {He, Chaoqun and Luo, Renjie and Bai, Yuzhuo and Hu, Shengding and Thai, Zhen and Shen, Junhao and Hu, Jinyi and Han, Xu and Huang, Yujie and Zhang, Yuxiang and others},
  booktitle = {Proceedings of the 62nd Annual Meeting of the Association for Computational Linguistics (Volume 1: Long Papers)},
  pages     = {3828--3850},
  year      = {2024}
}

@article{wang2024mmlu,
  title   = {Mmlu-pro: A more robust and challenging multi-task language understanding benchmark},
  author  = {Wang, Yubo and Ma, Xueguang and Zhang, Ge and Ni, Yuansheng and Chandra, Abhranil and Guo, Shiguang and Ren, Weiming and Arulraj, Aaran and He, Xuan and Jiang, Ziyan and others},
  journal = {Advances in Neural Information Processing Systems},
  volume  = {37},
  pages   = {95266--95290},
  year    = {2024}
}

@article{zhao2025one,
  title   = {One token to fool llm-as-a-judge},
  author  = {Zhao, Yulai and Liu, Haolin and Yu, Dian and Kung, Sunyuan and Chen, Meijia and Mi, Haitao and Yu, Dong},
  journal = {arXiv preprint arXiv:2507.08794},
  year    = {2025}
}

@article{du2026supergpqa,
  title   = {Supergpqa: Scaling llm evaluation across 285 graduate disciplines},
  author  = {Du, Xeron and Yao, Yifan and Ma, Kaijing and Wang, Bingli and Zheng, Tianyu and Liu, Minghao and Liang, Yiming and Jin, Xiaolong and Wei, Zhenlin and Zheng, Chujie and others},
  journal = {Advances in Neural Information Processing Systems},
  volume  = {38},
  year    = {2026}
}

@inproceedings{kazemi2025big,
  title     = {Big-bench extra hard},
  author    = {Kazemi, Mehran and Fatemi, Bahare and Bansal, Hritik and Palowitch, John and Anastasiou, Chrysovalantis and Mehta, Sanket Vaibhav and Jain, Lalit K and Aglietti, Virginia and Jindal, Disha and Chen, Yuanzhu Peter and others},
  booktitle = {Proceedings of the 63rd Annual Meeting of the Association for Computational Linguistics (Volume 1: Long Papers)},
  pages     = {26473--26501},
  year      = {2025}
}

@inproceedings{suzgun2023challenging,
  title     = {Challenging big-bench tasks and whether chain-of-thought can solve them},
  author    = {Suzgun, Mirac and Scales, Nathan and Sch{\"a}rli, Nathanael and Gehrmann, Sebastian and Tay, Yi and Chung, Hyung Won and Chowdhery, Aakanksha and Le, Quoc and Chi, Ed H and Zhou, Denny and others},
  booktitle = {Findings of the Association for Computational Linguistics: ACL 2023},
  pages     = {13003--13051},
  year      = {2023}
}

@article{hendrycks2020measuring,
  title   = {Measuring massive multitask language understanding},
  author  = {Hendrycks, Dan and Burns, Collin and Basart, Steven and Zou, Andy and Mazeika, Mantas and Song, Dawn and Steinhardt, Jacob},
  journal = {arXiv preprint arXiv:2009.03300},
  year    = {2020}
}

\newpage
\appendix
\section{Additional Details}
\label{app:details}

\Algref{alg:ace} summarizes the complete alternating co-evolution procedure of \method{}. Each round proceeds in four phases: (1) the Challenger proposes candidate questions, which the frozen Coder turns into executable anchors via execution consensus; (2) the Solver is updated on anchor-verified triplets with privileged step reweighting; (3) the Challenger is updated against the renewed Solver using grounded uncertainty and code-diversity rewards; and (4) the cross-round curriculum memory is refreshed with anchors of boundary problems ($0 < s_i < 1$).

\begin{algorithm*}[t]
\caption{\method{}: Anchored Co-Evolution}
\label{alg:ace}
\begin{algorithmic}[1]
\Require Base model weights $\pi_0$; number of rounds $R$; Solver/Challenger update steps $T_S, T_C$; Coder sample budget $K$; consensus threshold $m$; Solver sample count $N$; diversity weights $\lambda_{\mathrm{grp}}, \lambda_{\mathrm{mem}}$; temperature $\tau$; guidance parameters $\alpha, \epsilon$; memory bank $M \leftarrow \emptyset$
\Ensure Updated Challenger $Q_\theta$ and Solver $S_\phi$
\State Initialize Challenger $Q_\theta \leftarrow \pi_0$, Solver $S_\phi \leftarrow \pi_0$; freeze Coder $C \leftarrow \pi_0$
\For{round $= 1, \dots, R$}
    \Statex \hspace{\algorithmicindent}\textcolor{gray}{\textbf{Phase 1: Construct executable anchors}}
    \State Sample candidate questions $\mathcal{Q} \sim Q_\theta$; \quad $\mathcal{B} \leftarrow \emptyset$
    \For{each $q_i \in \mathcal{Q}$}
        \State Sample programs $\{c_{i,k}\}_{k=1}^{K} \sim C(\cdot \mid q_i)$; execute each in an isolated sandbox
        \If{$\max_{a} \bigl| \{ k : \operatorname{exec}(c_{i,k}) = a \} \bigr| \ge m$}
            \State $a_i^\star \leftarrow \operatorname{mode}\bigl( \{ \operatorname{exec}(c_{i,k}) \} \bigr)$;\quad $c_i^\star \leftarrow \arg\min_{c_{i,k} : \operatorname{exec}(c_{i,k}) = a_i^\star} \operatorname{length}(c_{i,k})$
            \State Sample $\{y_{i,n}\}_{n=1}^{N} \sim S_\phi(\cdot \mid q_i)$; \; $s_i \leftarrow \frac{1}{N} \sum_{n=1}^{N} \mathbbm{1}\bigl[ \operatorname{box}(y_{i,n}) \equiv a_i^\star \bigr]$
            \State Add $(q_i, a_i^\star, c_i^\star, s_i)$ to $\mathcal{B}$
        \Else
            \State Discard $q_i$
        \EndIf
    \EndFor
    \Statex \hspace{\algorithmicindent}\textcolor{gray}{\textbf{Phase 2: Update Solver with privileged step reweighting}}
    \For{step $= 1, \dots, T_S$}
        \State Sample $(q, a^\star, c^\star) \sim \mathcal{B}$; sample trajectories $\{y_j\}_{j=1}^{G} \sim S_\phi(\cdot \mid q)$
        \State $r_j \leftarrow \mathbbm{1}\bigl[ \operatorname{box}(y_j) \equiv a^\star \bigr]$; compute GRPO trajectory advantages $\{A_j\}$
        \For{each trajectory $y_j$ and token $\ell = 1, \dots, |y_j|$}
            \State $\delta_{j,\ell} \leftarrow \operatorname{sg}\bigl[ \log P_T(y_{j,\ell} \mid q, c^\star, a^\star, y_{j,<\ell}) - \log P_S(y_{j,\ell} \mid q, y_{j,<\ell}) \bigr]$
            \State $w_{j,\ell} \leftarrow \exp\bigl( \operatorname{sign}(A_j) \cdot \delta_{j,\ell} \bigr)$
            \State $\hat{A}_{j,\ell} \leftarrow A_j \bigl[ (1 - \alpha) + \alpha \, \operatorname{clip}(w_{j,\ell},\, 1 - \epsilon,\, 1 + \epsilon) \bigr]$
        \EndFor
        \State Update $\phi$ via GRPO with token advantages $\{ \hat{A}_{j,\ell} \}$ per \eqref{eq:advantage_reweight}
    \EndFor
    \Statex \hspace{\algorithmicindent}\textcolor{gray}{\textbf{Phase 3: Update Challenger with grounded curriculum rewards}}
    \For{step $= 1, \dots, T_C$}
        \State Sample verified candidates $\{(q_i, a_i^\star, c_i^\star, s_i)\} \subseteq \mathcal{B}$
        \For{each candidate $q_i$}
            \State $z_i \leftarrow \operatorname{Normalize}\bigl( \operatorname{Enc}(c_i^\star) \bigr)$
            \State $R_{\mathrm{unc}}(q_i) \leftarrow \min(s_i,\, 1 - s_i)$
            \State $\mathcal{D}_{\mathrm{grp}} \leftarrow \mathcal{D}(z_i; \{z_j\}_{j \neq i})$;\quad $\mathcal{D}_{\mathrm{mem}} \leftarrow \mathcal{D}(z_i; \operatorname{TopK}(M, z_i))$ per \eqref{eq:diversity_kernel}
            \State $R_i \leftarrow R_{\mathrm{unc}}(q_i) - \lambda_{\mathrm{grp}} \mathcal{D}_{\mathrm{grp}} - \lambda_{\mathrm{mem}} \mathcal{D}_{\mathrm{mem}}$
        \EndFor
        \State Update $\theta$ via GRPO with rewards $\{ R_i \}$ per \eqref{eq:challenger_reward}
    \EndFor
    \Statex \hspace{\algorithmicindent}\textcolor{gray}{\textbf{Phase 4: Refresh cross-round curriculum memory}}
    \For{each $(q_i, a_i^\star, c_i^\star, s_i) \in \mathcal{B}$ \textbf{with} $0 < s_i < 1$}
        \State $M \leftarrow M \cup \bigl\{ \operatorname{Normalize}(\operatorname{Enc}(c_i^\star)) \bigr\}$
    \EndFor
\EndFor
\State \Return $Q_\theta, S_\phi$
\end{algorithmic}
\end{algorithm*}

\section{Evaluation Benchmark}
\label{sec:tasks_and_evaluation}
\label{app:tasks_and_evaluation}
We assess our framework on a comprehensive suite of benchmarks. Although the question-generator prompt for our method is primarily focused on mathematical problem-solving, a key objective of our evaluation is to explore whether the resulting improvements in reasoning ability transfer to other domains. Therefore, our benchmarks fall into two main categories.

\paragraph{Mathematical Reasoning.}
We use seven challenging benchmarks: AMC, Minerva~\citep{lewkowycz2022solving}, MATH-500~\citep{hendrycks2021measuring}, GSM8K~\citep{cobbe2021training}, Olympiad-Bench~\citep{he2024olympiadbench}, AIME-2024, and AIME-2025. For these tasks, where answers can be complex, we employ \texttt{Qwen3.8-Max} as a programmatic judge to semantically verify the correctness of the final answer against the ground truth~\citep{zhao2025one}. For the difficult AMC and AIME benchmarks, we report the \textbf{mean@32} metric. For all other math benchmarks, we report accuracy based on greedy decoding.

\paragraph{General Domain Reasoning.}
To test for the generalization of reasoning ability, we evaluate the following challenging benchmarks:
\begin{itemize}
    \item \textbf{MMLU-Pro}~\citep{wang2024mmlu}: An enhanced version of the MMLU~\citep{hendrycks2020measuring} benchmark, featuring a more challenging suite of multi-task questions designed to provide a stricter evaluation of language model capabilities.
    \item \textbf{SuperGPQA}~\citep{du2026supergpqa}: A large-scale benchmark focused on graduate-level reasoning. It comprises questions across 285 distinct disciplines that have been verified to be unsearchable on the web, thereby isolating true reasoning ability from simple knowledge recall.
    \item \textbf{BBEH}~\citep{kazemi2025big}: This benchmark builds upon the foundation of BIG-Bench Hard~\citep{suzgun2023challenging} by incorporating a new selection of tasks specifically engineered to be more difficult, thus providing a more accurate measure of complex reasoning skills.
\end{itemize}
For this category, we follow the experimental setup, prompts, and evaluation code of General-Reasoner~\citep{ma2026general}, reporting Exact Match (EM) accuracy obtained via greedy decoding.

\section{Prompts}
\label{app:prompts}

We present the prompts used in \method{}: the Challenger prompt for question generation (Figure~\ref{fig:prompt_challenger}), the Coder prompt for program synthesis (Figure~\ref{fig:prompt_coder}), the Solver system prompt (Figure~\ref{fig:prompt_solver}), and the privileged context template used to instantiate the teacher for privileged step reweighting (Figure~\ref{fig:prompt_teacher}). The Challenger prompt is adapted from R-Zero~\citep{huang2025r}; all other prompts are designed for this work.

\begin{figure*}[!t]
\begin{promptbox}[\method{} Challenger System and User Prompts]
\footnotesize
\textbf{System:}\\
You are an expert competition-math problem setter.

\textbf{FIRST}, in your private scratch-pad, think step-by-step to design a brand-new, non-trivial problem. The problem could come from any field of mathematics, including but not limited to algebra, geometry, number theory, combinatorics, prealgebra, probability, statistics, and calculus. Aim for a difficulty such that fewer than 30\% of advanced high-school students could solve it. Avoid re-using textbook clich\'es or famous contest problems.

\textbf{THEN}, without revealing any of your private thoughts, output \textbf{exactly} the following two blocks:

\vspace{0.3em}
\begin{verbatim}
<question>
{The full problem statement on one or more lines}
</question>

\boxed{final_answer}
\end{verbatim}
\vspace{0.3em}

Do NOT output anything else---no explanations, no extra markup.

\vspace{0.6em}
\textbf{User:}\\
Generate one new, challenging reasoning question now. Remember to format the output exactly as instructed.
\end{promptbox}
\caption{\textbf{\method{} Challenger prompt.} The Challenger first designs a novel problem in a private scratch-pad and then emits only the question and its final answer. Generations that violate this format receive a constant truncation penalty and are discarded (\secref{sec:challenger}).}
\label{fig:prompt_challenger}
\end{figure*}

\begin{figure*}[!t]
\begin{promptbox}[\method{} Coder System and User Prompts]
\footnotesize
\textbf{System:}\\
You are an expert Python programmer and competition mathematician. Given a math problem, you write a self-contained Python script that computes the answer with exact/symbolic methods.

\vspace{0.3em}
\textbf{User:}\\
Solve the following problem by writing a Python script.

\vspace{0.3em}
\textbf{Requirements:}
\begin{enumerate}[leftmargin=*, noitemsep, topsep=2pt]
    \item Use \texttt{sympy}, \texttt{math}, \texttt{itertools}, \texttt{fractions}, or \texttt{collections} for exact computation. Avoid floating point when the answer is exact.
    \item Define a \texttt{solver()} function that returns the final answer, then call it and \texttt{print} the answer as the very last line of output.
    \item The script must be fully self-contained and runnable with \texttt{python script.py}. No user input, no external files.
    \item Output the code inside a single fenced block, in exactly the following format. No prose before or after.
\end{enumerate}

\vspace{0.3em}
\begin{verbatim}
```python
# fully self-contained script; the last line prints the answer
```
\end{verbatim}
\vspace{0.3em}

\textbf{Problem:}\\
\{question\}
\end{promptbox}
\caption{\textbf{\method{} Coder prompt.} The frozen Coder converts a question into a self-contained Python script using exact computation. $K$ independent programs sampled from this prompt are executed in a sandbox to form the execution consensus (\secref{sec:anchor}).}
\label{fig:prompt_coder}
\end{figure*}

\begin{figure}[!t]
\begin{promptbox}[\method{} Solver System Prompt]
\footnotesize
Please reason step by step, and put your final answer within \texttt{\textbackslash boxed\{\}}.
\end{promptbox}
\caption{\textbf{\method{} Solver system prompt.} The Solver produces a step-by-step reasoning chain terminated by a boxed final answer; $\operatorname{box}(y)$ extracts this answer and compares it against the anchor label $a^\star$ (\secref{sec:solver}).}
\label{fig:prompt_solver}
\end{figure}

\begin{figure*}[!t]
\begin{promptbox}[\method{} Privileged Teacher Context Template]
\footnotesize
The privileged teacher $P_T$ shares the Solver's weights and system prompt, but the anchor program $c^\star$ and its execution outcome $a^\star$ are inserted between the question $q$ and the reasoning trajectory:

\vspace{0.3em}
\begin{verbatim}
<privileged_information>
A reference Python solution is provided below. Use it only as
guidance for your reasoning; do not mention it in your answer.
```python
{code}
```
Running this script yields the answer: {answer}
</privileged_information>
\end{verbatim}
\vspace{0.3em}

The placeholders are filled with \{code\} (the anchor program $c^\star$) and \{answer\} (the anchor label $a^\star$). The student policy $P_S$ evaluates the same trajectory \emph{without} this block, and the token-level log-probability difference between the two contexts yields $\delta_t$ (\secref{sec:solver}).
\end{promptbox}
\caption{\textbf{Privileged teacher context template.} The anchor program and its execution outcome are wrapped in a privileged-information block and prepended to the student's context. The block is used only for privileged step reweighting and is withheld at inference time.}
\label{fig:prompt_teacher}
\end{figure*}

\end{document}